\documentclass[journal,twoside,web]{ieeecolor}
\usepackage{cite}
\usepackage{generic}
\usepackage{amsmath,amssymb,amsfonts}
\usepackage{algorithmic}
\usepackage{graphicx}
\usepackage{algorithm,algorithmic}
\usepackage{hyperref}
\hypersetup{hidelinks=true}
\usepackage{textcomp}
\providecommand{\refname}{References}
\usepackage{algorithm}
\usepackage{algorithmic}
\usepackage{amsmath}
\usepackage{amssymb}
\usepackage{booktabs}
\usepackage{multirow}
\usepackage{graphicx}
\usepackage{array}
\def\BibTeX{{\rm B\kern-.05em{\sc i\kern-.025em b}\kern-.08em
    T\kern-.1667em\lower.7ex\hbox{E}\kern-.125emX}}
\begin{document}
\title{PGR-CEUS: Phase-Grounded Reasoning for Contrast-Enhanced Ultrasound Video Diagnosis}
\author{Jiaxin Liu, Xinqi Du, Yang Ru, Zhuoya Zou and Jun Liu, \IEEEmembership{Member, IEEE}
\thanks{This paragraph of the first footnote will contain the date on 
which you submitted your paper for review. It will also contain support 
information, including sponsor and financial support acknowledgment. For 
example, ``This work was supported in part by the U.S. Department of 
Commerce under Grant 123456.'' }
\thanks{Jiaxin Liu, Yang Ru, Zhuoya Zou and Jun Liu are with the School of Electronic Information Engineering, Beihang University, China (e-mail: liujiaxinkw@buaa.edu.cn, ruyang@buaa.edu.cn, zouzy2001@buaa.edu.cn and liujun2019@buaa.edu.cn).}
\thanks{Xinqi Du is with School of Control Science and Engineering, Dalian University of Technology, China (e-mail: duxq@dlut.edu.cn).}}

\maketitle

\begin{abstract}
Vision-language models (VLMs) excel at natural video understanding yet remain limited in contrast-enhanced ultrasound (CEUS) video diagnosis. Diagnostic evidence concentrates in a few key phases of long video, missed by content-agnostic uniform sampling. In addition, lacking CEUS-specific knowledge and evidence-conclusion alignment, models are prone to hallucination and limited phase reasoning. To address these limitations, we propose PGR-CEUS, to our knowledge the first phase-grounded, interpretable diagnostic model for CEUS video. Specifically, we develop a time-intensity curve-guided adaptive frame sampling module (TAFS) that exploits contrast-enhancement dynamics to allocate more frames to diagnostically salient phases while reducing redundant sampling elsewhere under a limited frame budget. Building on this, we introduce a two-stage training strategy consisting of supervised fine-tuning for CEUS domain adaptation, followed by group relative policy optimization with a composite reward incorporating phase localization, phase sequence, and resampling consistency. This strategy encourages the model to generate diagnostic reasoning that is temporally grounded in key-phase imaging evidence while improving prediction robustness. We further construct CEUSBench, a CEUS diagnosis benchmark of 1321 video-instruction pairs, each annotated with key phases, diagnostic conclusion, and explicit reasoning trace. Experiments show that PGR-CEUS outperforms existing general and medical VLMs in both diagnostic accuracy and reasoning quality.
\end{abstract}


\section{Introduction}
\label{sec:introduction}
Contrast-enhanced ultrasound (CEUS) enables real-time visualization of contrast-agent perfusion dynamics, providing continuous spatiotemporal information for clinical diagnosis and assessment~\cite{claudon2013guidelines,vollert2022endocavitary,aium2024ceus}. Clinicians identify key events such as contrast arrival, peak enhancement, washout, or spillage from long sequences. This process is time-consuming, experience-dependent, and subject to intra-observer and inter-observer variability\cite{zhou2012value,schellhaas2018interobserver,faschingbauer2012subjective}.  Existing intelligent methods primarily focus on diagnostic predictions, with limited explicit linkage between diagnostic conclusions and supporting imaging evidence. Therefore, CEUS video diagnosis calls for an interpretable approach that identifies key phases and generates evidence-grounded diagnostic conclusions.

\begin{figure}[h!]
	\centering
    \includegraphics[width=1\linewidth]{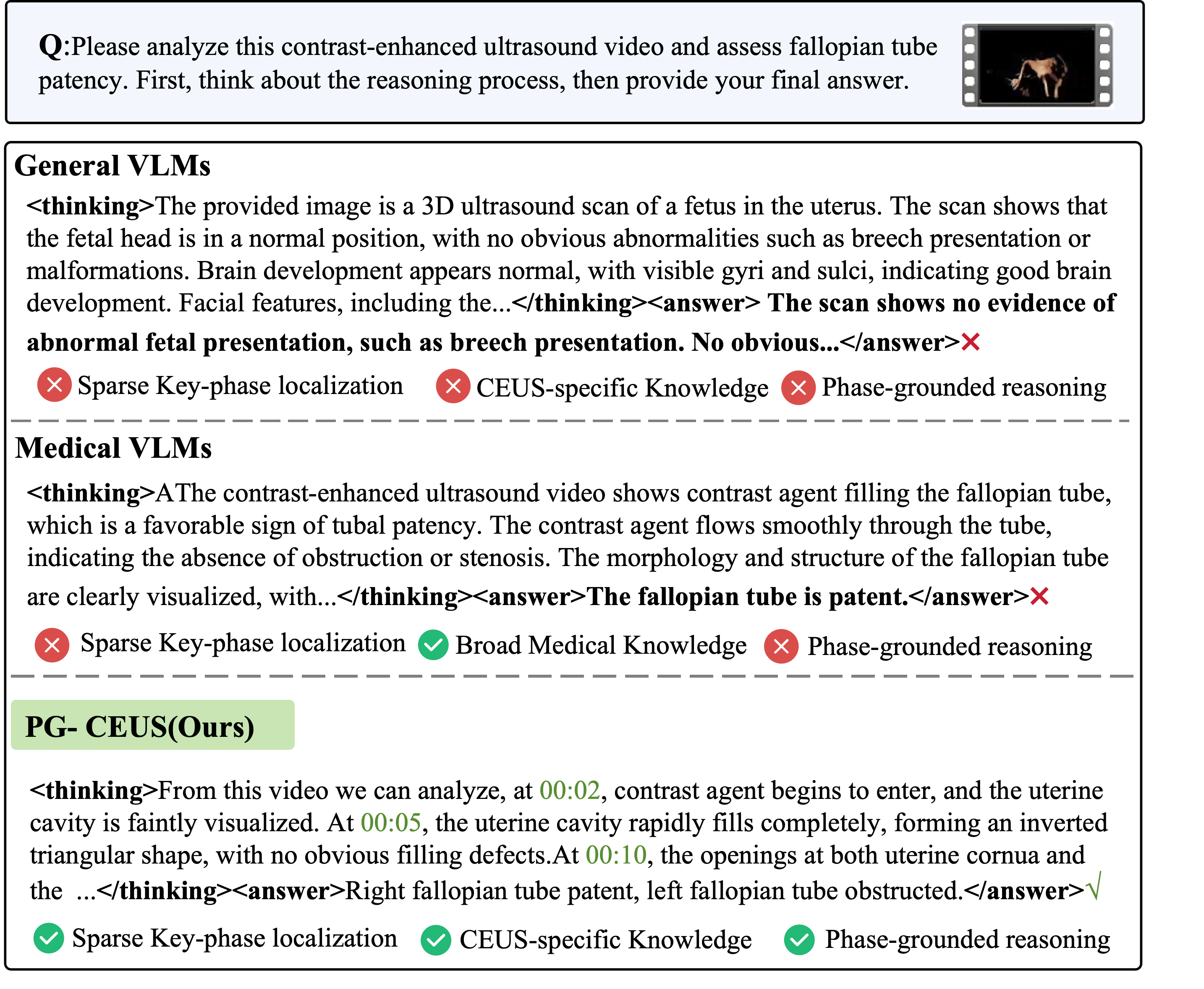}
	\caption{Comparison of VLMs on CEUS video diagnosis. PGR-CEUS provides stronger key-phase localization, CEUS-specific knowledge, and phase-grounded reasoning than general and medical VLMs.}
	\label{fig:figure1}
\end{figure}

Deep learning has advanced CEUS video diagnosis. Existing methods mainly use spatiotemporal convolutional networks, recurrent networks, and attention-based architectures to characterize contrast-enhancement dynamics and predict diagnostic categories~\cite{chen2021domain,wan2021hierarchical,zhou2024malignancy}. Temporal motion attention has also been explored for lesion tracking in CEUS videos~\cite{tian2023tracking}, providing an example of temporal modeling for video-based ultrasound analysis. Some studies further incorporate radiologist-inspired temporal attention or sonographer-guided diagnostic priors to improve dynamic feature representation~\cite{chen2021domain,chen2024sonographers}. 
Meanwhile, VLMs have demonstrated strong capabilities in natural video understanding, opening new avenues for CEUS video diagnostics\cite{wang2024qwen2,gao2025tcllava,han2025videoespresso,bannur2024maira2}. However, applying VLMs to CEUS video diagnosis, three key challenges remain unresolved: \textbf{i)} Sparse key-phase localization. Content-agnostic uniform sampling misses brief events under a limited frame budget, while denser sampling adds redundant frames and overhead. \textbf{ii)} Lacking CEUS-specific knowledge. Existing models map no relation among key phases, enhancement patterns, and diagnostic semantics and thus cannot translate observed dynamics into clinically valid conclusions. \textbf{iii)} Lacking phase-grounded reasoning. Optimizing only final conclusion correctness cannot ensure that reasoning relies on enhancement evidence at the key phases, leading to models prone to conclusions unsupported by imaging findings, as illustrated in Fig.~\ref{fig:figure1}.

Cross-phase reasoning grounded in temporal imaging evidence is central to reliable CEUS diagnosis. However, a correct diagnostic conclusion does not necessarily ensure that the model has identified the relevant key phases or grounded its explanation in the corresponding imaging evidence. Supervised fine-tuning (SFT) can adapt VLMs to domain-specific diagnostic instructions, but its token-level training objective does not independently evaluate the temporal accuracy or evidence grounding of generated reasoning. Recent studies have explored reinforcement learning to improve medical VLM reasoning and generalization~\cite{pan2025medvlm,lai2026med}. Nevertheless, reward functions based solely on diagnostic accuracy or output formatting do not explicitly assess whether predicted events are correctly localized and temporally ordered. These limitations highlight the need for phase-aware supervision that considers key-event localization, temporal ordering, and consistency between imaging evidence and diagnostic conclusions.

To address these challenges, we propose PGR-CEUS, a phase-grounded framework for interpretable CEUS video diagnosis. Specifically, we develop a time-intensity curve (TIC)-guided adaptive frame sampling module (TAFS) to characterize contrast-enhancement dynamics and allocate frames according to temporal saliency. By sampling more densely around salient enhancement phases and sparsely in less informative intervals, TAFS improves key-phase coverage within a limited visual token budget. Building on this, we introduce a two-stage training strategy consisting of supervised fine-tuning for CEUS domain adaptation, followed by group relative policy optimization~\cite{shao2024deepseekmath} to enhance phase-grounded reasoning. We design a composite reward incorporating phase localization, phase sequence, and resampling consistency, in addition to diagnostic accuracy and output-format constraints. These complementary rewards encourage diagnostic predictions to remain consistent with temporally localized imaging evidence and improve robustness to variations in frame sampling. Furthermore, we construct CEUSBench, a CEUS diagnostic benchmark comprising 1321 video-instruction pairs annotated with key phases, diagnostic conclusions, and explicit reasoning traces. Experiments demonstrate that PGR-CEUS outperforms general-purpose and medical VLM baselines in both diagnostic performance and reasoning quality. Our main contributions are summarized as follows:
\begin{itemize}
\item We propose PGR-CEUS, a phase-grounded framework for interpretable CEUS video diagnosis that associates diagnostic reasoning with temporally localized key-phase imaging evidence.
\item We develop a TIC-guided adaptive frame sampling module that exploits contrast-enhancement dynamics to improve key-phase coverage under a limited visual token budget.
\item  We introduce a two-stage training strategy combining supervised fine-tuning and group relative policy optimization, with a composite reward incorporating phase localization, phase sequence, and resampling consistency to strengthen evidence-grounded reasoning and diagnostic robustness.
\item We construct CEUSBench, a diagnostic benchmark comprising 1321 CEUS video-instruction pairs with key-phase annotations, diagnostic conclusions, and explicit reasoning traces
\end{itemize}

\section{Related Work}
\subsection{Vision-Language Models}
Recent advances in vision-language models (VLMs) have extended multimodal understanding from static images to multi-image and video scenarios. Video-ChatGPT~\cite{maaz2024video} explores instruction-following video conversations. Video-LLaMA~\cite{zhang2023video} introduces a video Q-Former to capture temporal information, while Video-LLaVA~\cite{lin2024videollava} learns unified image-video representations through alignment before projection. LLaVA-OneVision~\cite{li2024llava} unifies single-image, multi-image, and video understanding, facilitating cross-scenario visual task transfer. Qwen2-VL~\cite{wang2024qwen2} adopts dynamic-resolution processing and multimodal rotary position embedding to accommodate varying visual resolutions and encode temporal information. InternVL2.5~\cite{chen2024expanding} improves multimodal understanding through model, data, and test-time scaling. TimeChat~\cite{ren2024timechat} incorporates timestamp-aware frame encoding and a sliding video Q-Former to support long-video understanding and temporal localization, while Qwen3-VL~\cite{bai2025qwen3} integrates interleaved multimodal rotary position encoding, DeepStack visual feature fusion, and text-based temporal alignment to enhance spatiotemporal understanding. To improve efficiency under limited visual token budgets, adaptive frame selection methods such as AKS~\cite{tang2025aks}, M-LLM-based frame selection~\cite{hu2025frameselection}, BOLT~\cite{liu2025bolt}, Q-Frame~\cite{zhang2025q}, and MDP3~\cite{sun2025mdp3} aim to retain informative video content while reducing redundant visual inputs. In the medical domain, LLaVA-Med~\cite{li2023llavamed} adapts visual instruction tuning to biomedical image understanding, Med-Flamingo~\cite{moor2023med} explores few-shot medical visual question answering through multimodal in-context learning, and HuatuoGPT-Vision~\cite{chen2024huatuogptvision} advances medical multimodal understanding through medical visual instruction tuning. Despite these advances, existing VLMs are not specifically tailored to CEUS video diagnosis, which requires identifying diagnostically relevant enhancement phases and interpreting their temporal relationships. Moreover, explicitly grounding diagnostic conclusions in temporally localized CEUS evidence remains an important challenge for reliable and interpretable video-based diagnosis.

\subsection{CEUS Video Diagnosis}
Early CEUS computer-aided diagnosis relied on time-intensity curves (TICs), perfusion parameters, and handcrafted features for lesion characterization using conventional machine learning methods~\cite{shiraishi2008computer,streba2012contrast,theek2018radiomic}. Turco et al.~\cite{turco2022interpretable} further combined temporal perfusion and spatial texture features for interpretable classification of focal liver lesions. With the development of deep learning, subsequent methods explored end-to-end spatiotemporal modeling of contrast-enhancement dynamics. Chen et al.~\cite{chen2021domain} employed a 3D convolutional network with radiologist-inspired temporal and channel attention for breast CEUS diagnosis. Wan et al.~\cite{wan2021hierarchical} proposed HiTAN, which integrates local-to-global temporal aggregation with GRU-based hierarchical classification for thyroid nodule diagnosis. Zhou et al.~\cite{zhou2024malignancy} combined CNNs and LSTMs to distinguish benign from malignant liver lesions using CEUS sequences across different enhancement phases. Chi et al.~\cite{chi2024dual} introduced a dual-branch cross-modality attention network to jointly exploit US images and CEUS videos for thyroid nodule segmentation and classification. Guo et al.~\cite{guo2025radiomics} incorporated radiomics-derived knowledge into a deep learning framework for breast cancer diagnosis using CEUS videos. Chen et al.~\cite{chen2024sonographers} further incorporated microvascular infiltration awareness and temporal projection attention to model sonographer-inspired diagnostic cues in dynamic CEUS. Xie et al.~\cite{xie2025intraoperative} developed an automatic TIC analysis network for intraoperative glioma IDH status prediction from CEUS videos. Beyond classification, Duan et al.~\cite{duan2025btsnet} proposed a bi-modal temporal segmentation network for dynamic CEUS videos, enabling lesion segmentation and automated TIC generation. Despite advances in spatiotemporal modeling, domain knowledge integration, and video analysis, existing approaches predominantly focus on task-specific prediction or segmentation, without explicitly aligning timestamped key-phase evidence with natural-language diagnostic reasoning.

\begin{figure*}[h!]
	\centering
    \includegraphics[width=1\linewidth]{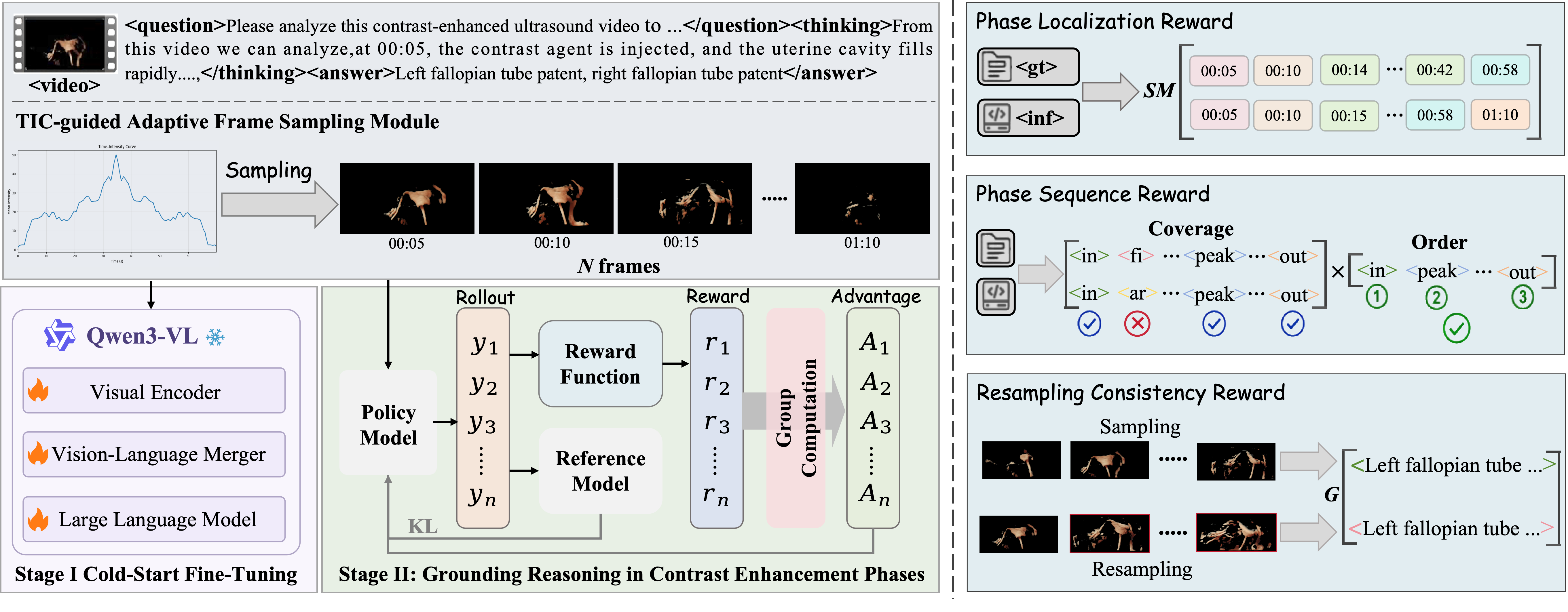}
	\caption{Illustration of the PGR-CEUS framework. The upper-left part shows the TIC-guided Adaptive Frame Sampling (TAFS) module, which samples video input. The lower-left part shows the two-stage training process. The right part shows the reward design.}
	\label{fig:figure2}
\end{figure*}

\section{Method}
To train PGR-CEUS for phase-grounded diagnostic reasoning, we constructed CEUSBench, a dataset comprising CEUS video-instruction pairs with annotated key phases, diagnostic conclusions, and explicit reasoning traces. As illustrated in Fig.~\ref{fig:figure2}, PGR-CEUS consists of a TIC-guided adaptive frame sampling module (TAFS) and a two-stage training framework. TAFS selects informative frames according to temporal saliency derived from the time-intensity curve (TIC), enabling key-phase representation under a limited visual token budget. Stage I adapts the model to CEUS-specific diagnostic tasks through supervised fine-tuning, while Stage II further optimizes its reasoning through group relative policy optimization with a composite reward incorporating phase localization, phase sequence, and resampling consistency. Together, these components aim to improve diagnostic performance and encourage reasoning that is grounded in temporally localized imaging evidence.

\subsection{TIC-guided Adaptive Frame Sampling}

\noindent\textbf{Salient Frame Selection.}
To capture sparsely distributed key phases in a CEUS video under a limited frame budget, we develop a TIC-guided adaptive frame sampling strategy that does not require explicit lesion localization. Given a video $V=\{I_t\}_{t=1}^{T}$, we first identify the region exhibiting strong temporal intensity variations. For each pixel $p$, its enhancement amplitude is estimated using the robust temporal range
\begin{equation}
r(p)=\bar I_{95}(p)-\bar I_{5}(p)
\label{eq:amplitude}
\end{equation}
where $\bar I_{95}(p)$ and $\bar I_{5}(p)$ denote the $95$th and $5$th percentiles of the temporal intensity sequence at pixel $p$, respectively. The region with the strongest temporal variations is defined as
\begin{equation}
\Omega=\{p\mid r(p)\geq Q_{1-q}(r)\}
\end{equation}
where $Q_{1-q}(r)$ denotes the $(1-q)$ quantile of the amplitude map and $q\in(0,1)$ specifies the retained fraction of pixels with the largest enhancement amplitudes. The region-averaged intensity curve is then computed as
\begin{equation}
C_{\mathrm{raw}}(t)=
\frac{1}{|\Omega|}
\sum_{p\in\Omega}I(p,t)
\label{eq:point-intensity}
\end{equation}
where $I(p,t)$ denotes the intensity of pixel $p$ at frame $t$. This curve serves as the time-intensity curve (TIC) for characterizing the temporal enhancement dynamics.

We apply a Savitzky--Golay filter to smooth the TIC and estimate its first- and second-order temporal derivatives. The smoothed TIC and the temporal axis are normalized to $[0,1]$. The phase saliency is defined as
\begin{equation}
s(t)=\alpha\,\hat g_1(t)+(1-\alpha)\,\hat g_2(t)
\qquad \alpha\in[0,1]
\label{eq:saliency}
\end{equation}
where $\hat g_1(t)$ and $\hat g_2(t)$ denote the magnitudes of the first- and second-order derivatives, respectively, normalized by their corresponding $99$th percentiles. The first-order derivative captures the rate of enhancement change, whereas the second-order derivative reflects changes in that rate. Their combination provides a temporal saliency measure for identifying diagnostically informative phases.

To preserve the peak enhancement phase, we define the peak anchor as
\begin{equation}
t^{*}=\min\{\arg\max_{t} C(t)\}
\end{equation}
where $C(t)$ denotes the smoothed TIC. The candidate set is defined as
\begin{equation}
\mathcal{P}=
\left\{
t\in\mathcal{M}
\mid
s(t)\geq\beta s_{\max},\
|t-t^{*}|>w
\right\}
\label{eq:candidates}
\end{equation}
where $\mathcal{M}$ denotes the set of local maxima of the phase saliency, $s_{\max}=\max_{\tau}s(\tau)$, $\beta$ is a saliency threshold, and $w$ specifies the minimum temporal separation from the peak anchor. The anchor set is constructed as
\begin{equation}
\mathcal{A}=\{t^{*}\}\cup
\operatorname{Sel}_{m-1}(\mathcal{P})
\label{eq:anchors}
\end{equation}
where $\operatorname{Sel}_{m-1}$ selects $m-1$ additional anchors from the candidate set while enforcing a minimum pairwise separation of $w$. The selection prioritizes coverage of the wash-in and wash-out phases, with the remaining anchors selected according to saliency. Thus, the anchor set contains $m$ frames, including the peak anchor, provided that sufficient eligible candidates are available.

Let $\mathcal{T}=\{1,\ldots,T\}$ denote the set of original frame indices. Given a sampling budget $N$ satisfying $m\leq N\leq T$, we retain the anchor set $\mathcal{A}$ and sample an additional set $\mathcal{S}\subseteq\mathcal{T}\setminus\mathcal{A}$ of $N-|\mathcal{A}|$ frames without replacement. The sampling weights are defined as
\begin{equation}
\psi(t)=
\frac{s(t)+\epsilon_0}
{\displaystyle\sum_{\tau\in\mathcal{T}\setminus\mathcal{A}}
[s(\tau)+\epsilon_0]},
\qquad t\in\mathcal{T}\setminus\mathcal{A}
\label{eq:sampling}
\end{equation}
where $\epsilon_0>0$ prevents zero sampling weights. Frames with higher temporal saliency are assigned larger sampling weights, while the positive offset allows frames with lower saliency to remain eligible for selection. The final frame set is
\begin{equation}
\mathcal{F}=\mathcal{A}\cup\mathcal{S}
\end{equation}
which contains $N$ distinct frames when $|\mathcal{A}|=m$ and the sampling constraints are satisfied. The selected frames are subsequently ordered chronologically before being passed to the vision-language model.

\noindent\textbf{Time-Aware Serialization.}
To preserve the temporal context of the selected frames, each frame is associated with its timestamp in seconds:
\begin{equation}
u_i=\frac{t_i-1}{f} \qquad i=1,\ldots,N
\end{equation}
where $t_i$ is the original frame index in the video and $f$ is the video frame rate. The model input consists of the task instruction and the selected video frames accompanied by their timestamps, enabling the model to relate visual observations to their temporal positions in the CEUS sequence.

\subsection{Two-stage Training Strategy}
\noindent\textbf{Stage I: Eliciting Reasoning via Cold-Start Fine-Tuning.}
We first perform supervised fine-tuning (SFT) to adapt Qwen3-VL-4B to CEUS video understanding, incorporating CEUS-specific diagnostic knowledge while leveraging the pretrained model's existing multimodal capabilities. We use CEUSBench, which provides diagnostic conclusions, reasoning chains, and salient-phase annotations for supervised training. Each training sample is represented as a pair $(q,y)$, where $q=(x_{\mathrm{inst}},\mathcal{F})$ comprises the task instruction and the timestamped frame sequence, and $y=y_{1:L}$ denotes the target response containing the diagnostic reasoning and conclusion. We adopt low-rank adaptation (LoRA), freezing the pretrained weights and introducing trainable low-rank parameter updates of rank $r$ into the vision encoder, vision-language merger, and large language model. The SFT objective is defined as
\begin{equation}
\mathcal{L}_{\mathrm{SFT}}(\theta)
=
-\mathbb{E}_{(q,y)\sim\mathcal{D}}
\left[
\sum_{l=1}^{L}
\log \pi_{\theta}
\left(y_l\mid y_{<l},q\right)
\right]
\label{eq:sft}
\end{equation}
where $L$ denotes the target response length, $\mathcal{D}$ is the training set, and $\theta$ represents the trainable LoRA parameters. The resulting policy model as the initialization for Stage II.

\noindent\textbf{Stage II: Grounding Reasoning in Contrast Enhancement Phases.}
Stage I adapts the model to CEUS-specific diagnostic tasks through supervised fine-tuning. However, standard likelihood optimization does not explicitly constrain key-phase localization, temporal ordering, or the consistency between imaging evidence and diagnostic conclusions. We therefore introduce group relative policy optimization (GRPO)~\cite{shao2024deepseekmath} with a composite reward incorporating phase localization, phase sequence, and resampling consistency. The total reward is defined as
\begin{equation}
R_i=
\lambda_{\mathrm{acc}}r_i^{\mathrm{acc}}
+\lambda_{\mathrm{fmt}}r_i^{\mathrm{fmt}}
+\lambda_{\mathrm{loc}}r_i^{\mathrm{loc}}
+\lambda_{\mathrm{seq}}r_i^{\mathrm{seq}}
+\lambda_{\mathrm{cst}}r_i^{\mathrm{cst}}
\label{eq:total-reward}
\end{equation}
where the five terms represent diagnostic accuracy, output format, phase localization, phase sequence, and resampling consistency, respectively. The nonnegative weights satisfy $\sum_k\lambda_k=1$, and each sub-reward is normalized to $[0,1]$.

The diagnostic accuracy reward evaluates whether the predicted diagnostic category matches the ground truth:
\begin{equation}
r_i^{\mathrm{acc}}=\mathbf{1}[\hat y_i=y^*],
\label{eq:diag-reward}
\end{equation}
where $\hat y_i$ is the diagnostic category parsed from response $o_i$, and $y^*$ is the ground-truth category. An unparsable category receives zero reward. The format reward is defined as
\begin{equation}
r_i^{\mathrm{fmt}}=
\begin{cases}
1, & \text{if the required output format is satisfied}\\
0, & \text{otherwise}
\end{cases}
\label{eq:fmt-reward}
\end{equation}
where a valid response places the reasoning and final diagnostic conclusion within the prescribed \texttt{<think>...</think>} and \texttt{<answer>...</answer>} tags.

\noindent\textbf{Phase Localization Reward.}
We parse the predicted phases from response $o_i$ as
$\hat{\mathcal P}_i=\{(\hat p_{i,l},\hat c_{i,l})\}_{l=1}^{n_i}$, where $\hat p_{i,l}$ and $\hat c_{i,l}$ denote the predicted timestamp and event type, respectively. The expert annotations are $\mathcal G=\{(a_j,c_j)\}_{j=1}^{M}$. A prediction can match a reference only if their event types agree and their timestamps differ by at most $3\eta$. For each eligible pair, we define the temporal similarity as
\begin{equation}
\phi_{lj}=
\exp\left(-\frac{(\hat p_{i,l}-a_j)^2}{2\eta^2}\right)
\label{eq:soft-match}
\end{equation}
where $\eta$ controls the temporal tolerance. Let $S_i^*$ denote the maximum total similarity obtained through one-to-one matching between predicted and annotated phases, with ineligible pairs excluded. The localization reward is
\begin{equation}
r_i^{\mathrm{loc}}=
\begin{cases}
1, & n_i+M=0 \\[2pt]
\displaystyle\frac{2S_i^*}{n_i+M}, & \text{otherwise}
\end{cases}
\label{eq:grd-reward}
\end{equation}
This reward penalizes missed events and unsupported predictions while assigning higher scores to temporally accurate matches.

\noindent\textbf{Phase Sequence Reward.}
To evaluate temporal ordering, let $\hat E_i$ and $E^*$ denote the sets of predicted and annotated phase labels, respectively. The coverage score is
\begin{equation}
C_i=
\begin{cases}
1, & |\hat E_i|+|E^*|=0 \\[2pt]
\displaystyle\frac{2|\hat E_i\cap E^*|}
{|\hat E_i|+|E^*|}, & \text{otherwise}
\end{cases}
\label{eq:ord-cov}
\end{equation}
After removing labels absent from the reference and retaining only the first occurrence of each label, we evaluate the ordering of the remaining predicted phases against the canonical sequence $\sigma^*$. Let $\tilde m_i$ be the number of remaining phases. The ordering score is
\begin{equation}
O_i=
\begin{cases}
1, & \tilde m_i<2 \\[2pt]
\displaystyle\frac{2N_i^{\mathrm{con}}}
{\tilde m_i(\tilde m_i-1)}, & \tilde m_i\geq2
\end{cases}
\label{eq:ord-correct}
\end{equation}
where $N_i^{\mathrm{con}}$ is the number of concordant event pairs whose relative order agrees with $\sigma^*$. The sequence reward is
\begin{equation}
r_i^{\mathrm{seq}}=C_iO_i
\label{eq:ord-reward}
\end{equation}
This reward jointly evaluates phase coverage and temporal ordering.

\noindent\textbf{Resampling Consistency Reward.}
We construct a perturbed input $q'$ by resampling the non-anchor frames while keeping the anchor set $\mathcal A$ fixed. A reference diagnostic category $\hat y'$ is obtained by greedy decoding from the rollout policy on $q'$, and is held fixed during reward computation. We define
\begin{equation}
r_i^{\mathrm{cst}}=
r_i^{\mathrm{acc}}\mathbf{1}[\hat y_i=\hat y']
\label{eq:cst-reward}
\end{equation}
The consistency reward is granted only when the predicted category is correct and agrees with the reference prediction under resampling. A stable but incorrect prediction receives no consistency reward.

For each prompt $q$, we sample a group of $G$ responses $\{o_i\}_{i=1}^{G}$ from the rollout policy $\pi_{\theta_{\mathrm{old}}}$. The group-relative advantage is computed by normalizing the composite rewards within the group:
\begin{equation}
\hat A_i=
\frac{R_i-\operatorname{mean}(\{R_j\}_{j=1}^{G})}
{\operatorname{std}(\{R_j\}_{j=1}^{G})+\epsilon_A}
\label{eq:group-advantage}
\end{equation}
where $\epsilon_A>0$ is a numerical stability constant. The current policy $\pi_\theta$ is optimized by maximizing the clipped GRPO objective with KL regularization:
\begin{equation}
\begin{aligned}
\mathcal{J}_{\mathrm{GRPO}}(\theta)
&=\mathbb{E}\Bigg[\frac{1}{G}\sum_{i=1}^{G}
\frac{1}{|o_i|}\sum_{t=1}^{|o_i|}
\Big(\min\big(\rho_{i,t}\hat{A}_i,\\
&\quad \operatorname{clip}(\rho_{i,t},1-\epsilon,1+\epsilon)
\hat{A}_i\big)-\beta D_{\mathrm{KL}}^{i,t}\Big)\Bigg]
\end{aligned}
\label{eq:grpo-objective}
\end{equation}
where
\begin{equation}
\rho_{i,t}=
\frac{\pi_\theta(o_{i,t}\mid q,o_{i,<t})}
{\pi_{\theta_{\mathrm{old}}}(o_{i,t}\mid q,o_{i,<t})}
\label{eq:importance-ratio}
\end{equation}
is the token-level importance sampling ratio. Here, $\epsilon$ is the clipping parameter, $\beta$ controls the strength of KL regularization, and $D_{\mathrm{KL}}^{i,t}$ denotes the token-level KL penalty between the current policy and the reference policy $\pi_{\mathrm{ref}}$ at position $t$. The reference policy remains fixed during policy optimization. Maximizing this objective favors responses with higher group-relative rewards while constraining policy updates and limiting deviation from the reference policy.

\section{Experiments}
We conducted comprehensive experiments on CEUS video diagnosis to evaluate the effectiveness of PGR-CEUS. The results show that PGR-CEUS significantly outperforms existing general-purpose and medical VLM baselines in diagnostic performance. We further evaluate the proposed TAFS module and composite reward through targeted analyses. The results demonstrate that TAFS improves the coverage of diagnostically key phases under a limited frame budget, while the composite reward enhances the consistency between diagnostic reasoning and imaging evidence, increasing the verifiability of the reasoning chain.

\subsection{Experimental Setup}
\noindent\textbf{Datasets.} We evaluate PGR-CEUS on CEUSBench, a video diagnostic benchmark for fallopian tube patency assessment. Collected at the Reproductive Medicine Center of Peking University Third Hospital, the dataset comprises 1,321 patients and 1,321 CEUS videos, with patient ages ranging from 24 to 44 years. The videos were acquired using a GE HealthCare ultrasound system with an RIC5-9-D probe and the HyCoSy Routine/GYN preset. Two sonographers with more than three years of experience participated in quality control, focusing on the uterine cornua, fallopian tubes, and fimbrial regions. The annotations include four-category patency labels for each fallopian tube and diagnostic reasoning traces linking key phases, imaging findings, and side-specific diagnostic conclusions. We split the dataset into training and test sets at the patient level using an 8:2 ratio to prevent data from the same patient from appearing in both sets. The study was reviewed and approved by the relevant ethics committee, with approval number 2022-KY-096-01.

\noindent\textbf{Metric.} We evaluate the diagnostic performance of PGR-CEUS using five complementary metrics: accuracy, F1-score, specificity, sensitivity, and the area under the receiver operating characteristic curve (AUC). To assess the quality of model-generated reasoning, we use GPT-5.6 as an independent evaluator. Specifically, we randomly select 160 samples from the test set and collect the reasoning outputs generated by PGR-CEUS and the baseline models for the same samples. These outputs are presented to GPT-5.6 in pairwise comparisons, and the evaluator determines which reasoning output is superior or whether the two are comparable. The comparisons assess three dimensions: diagnostic reasoning accuracy, logical coherence, and grounding in key-phase imaging evidence. We summarize the results using win, tie, and loss ratios.

\noindent\textbf{Baselines.} We compare PGR-CEUS against three categories of baselines using a unified prompting approach that incorporates formatted examples. The first category consists of general-purpose VLMs, including Qwen2.5-3B and Qwen3-4B. The second category comprises medical VLMs, specifically Fleming-8B. The third category consists of fine-tuned baselines. Specifically, we perform supervised fine-tuning (SFT) on Qwen2.5-3B and Qwen3-4B using CEUSBench, denoted as Qwen2.5-3B (SFT) and Qwen3-4B (SFT), respectively.

\noindent\textbf{Implementation Details.} We adopt Qwen3-VL-4B as the backbone architecture for training. For the TAFS module, we set $q=0.1$, $\alpha=0.5$, $w=3$, $\beta=0.3$, $m=7$, $N=32$, and $\epsilon_0=10^{-3}$. For the cold start, train on a single 80 GB NVIDIA A100 GPU with a batch size of 2 for 7 epochs. Subsequently, GRPO training on four  80 GB NVIDIA A100 GPUs with a group size of $G=8$ and a batch size of $32$ for 600 steps. The five reward weights $\lambda_{\mathrm{acc}}$, $\lambda_{\mathrm{fmt}}$,
$\lambda_{\mathrm{loc}}$, $\lambda_{\mathrm{seq}}$, and $\lambda_{\mathrm{cst}}$ are
set to $0.4$, $0.1$, $0.2$, $0.2$, and $0.1$, respectively (summing to one),
and the tolerance $\eta$ for phase localization is set to $1$~s.

\begin{table*}[h!]
\centering
\caption{Comparison of diagnostic performance on CEUSBench. The best and second-best results are shown in \textbf{bold} and \underline{underlined}, respectively}
\label{tab:main-results}
\begin{tabular}{l|l|ccccc}
\toprule
Category & Method & Accuracy & F1-score & Specificity & Sensitivity & AUC \\
\midrule
\multirow{2}{*}{General}
& Qwen2.5-3B & 0.214 & 0.178 & 0.521 & 0.597 & 0.534 \\
& Qwen3-4B & 0.231 & 0.247 & 0.548 & 0.635 & 0.569 \\
\midrule
Medical
& Fleming-8B & 0.288 & 0.239 & 0.537 & 0.644 & 0.546 \\
\midrule
\multirow{2}{*}{SFT}
& Qwen2.5-3B (SFT) & 0.597 & 0.604 & 0.634 & 0.641 & 0.647 \\
& Qwen3-4B (SFT) & \underline{0.614} & \underline{0.627} & \underline{0.673} & \underline{0.694} & \underline{0.721} \\
\midrule
\textbf{Ours}
& \textbf{PGR-CEUS} & \textbf{0.783} & \textbf{0.791} & \textbf{0.788} & \textbf{0.806} & \textbf{0.836} \\
\bottomrule
\end{tabular}
\end{table*}

\subsection{Main Results}

\noindent\textbf{Quantitative analysis.}
Table~\ref{tab:main-results} summarizes the diagnostic performance of PGR-CEUS and the baseline models on CEUSBench. We compare PGR-CEUS with general-purpose VLMs, including Qwen2.5-3B and Qwen3-4B, a medical VLM, Fleming-8B, and models fine-tuned on CEUSBench, namely Qwen2.5-3B (SFT) and Qwen3-4B (SFT).

The general-purpose VLMs achieve limited diagnostic performance, with accuracies of 0.214 and 0.231 for Qwen2.5-3B and Qwen3-4B, respectively. Their relatively low F1-scores and AUC values further indicate difficulties in distinguishing diagnostic categories from CEUS videos. Fleming-8B achieves a higher accuracy of 0.288, but its performance remains substantially below that of the CEUS-specific SFT models. This suggests that general medical knowledge alone is insufficient for reliable CEUS video diagnosis, particularly when interpreting temporal enhancement patterns and side-specific diagnostic findings.

Fine-tuning on CEUSBench substantially improves diagnostic performance for both general-purpose VLMs. The accuracy of Qwen2.5-3B increases from 0.214 to 0.597, while that of Qwen3-4B increases from 0.231 to 0.614. Improvements are also observed in F1-score, specificity, sensitivity, and AUC for both models. In particular, Qwen3-4B (SFT) achieves an AUC of 0.721, compared with 0.569 for its original counterpart. These improvements highlight the value of CEUS-specific domain adaptation and the supervision provided by diagnostic labels, key-phase annotations, and reasoning traces.

PGR-CEUS achieves the best performance across all five evaluation metrics, reaching an accuracy of 0.783, an F1-score of 0.791, a specificity of 0.788, a sensitivity of 0.806, and an AUC of 0.836. Compared with Qwen3-4B (SFT), PGR-CEUS improves accuracy by 0.169. It also improves F1-score, specificity, sensitivity, and AUC by 0.164, 0.115, 0.112, and 0.115, respectively. Notably, the improvements across both sensitivity and specificity indicate that the performance gain is not limited to identifying positive cases but also extends to correctly recognizing negative cases. The higher AUC further suggests improved overall discrimination between diagnostic categories. These results demonstrate that PGR-CEUS provides consistent improvements over the evaluated baselines, supporting the effectiveness of phase-aware sampling and reward-guided optimization for CEUS video diagnosis.

\begin{figure}[h!]
	\centering
    \includegraphics[width=1\linewidth]{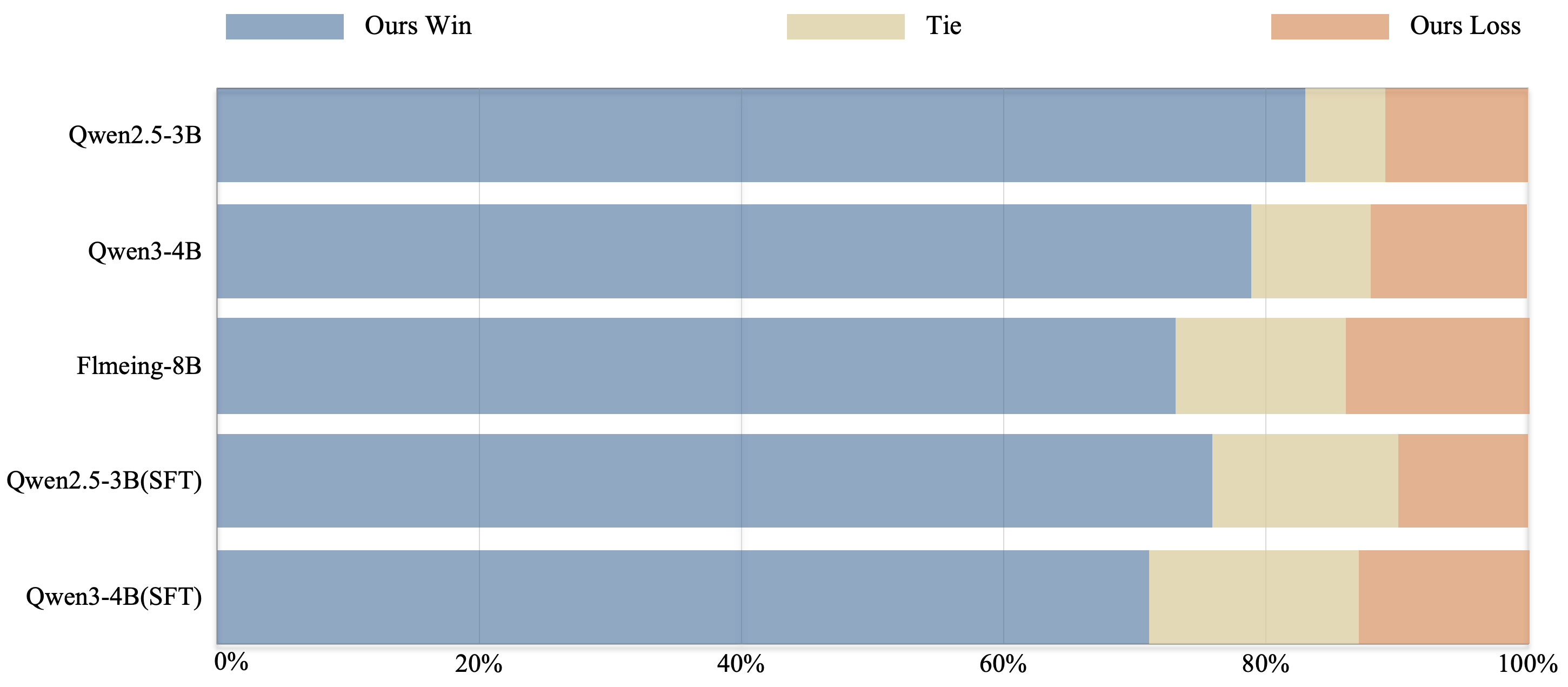}
	\caption{Reasoning process comparisons of PGR-CEUS with other
VLMs via GPT-5.6}
	\label{fig:figure3}
\end{figure}

\noindent\textbf{Reasoning Capability Evaluation.}
To assess the quality of the reasoning chains generated by PGR-CEUS, we employed GPT-5.6 as an independent judge. For each test sample, the reasoning outputs from PGR-CEUS and each baseline were presented in pairs, and the judge determined which output demonstrated superior reasoning or whether the two were comparable. Fig.~\ref{fig:figure3} summarizes the win, tie, and loss ratios of PGR-CEUS against each baseline. PGR-CEUS achieved a higher win rate than loss rate against all evaluated models, indicating a consistent preference for its generated reasoning under the pairwise evaluation protocol. Compared with the general-purpose VLMs, PGR-CEUS achieved win rates of approximately 83\% and 79\% against Qwen2.5-3B and Qwen3-4B, respectively. In particular, the win rate against Qwen3-4B substantially exceeded the loss rate of approximately 12\%, suggesting that general-purpose video understanding capabilities alone may be insufficient to generate diagnostic reasoning tailored to CEUS-specific enhancement dynamics and temporal evidence. PGR-CEUS also outperformed the medical VLM Fleming-8B in the pairwise comparison, with a win rate of approximately 73\%. This result suggests that general medical-domain adaptation does not necessarily translate into reasoning that is well aligned with the temporal characteristics of CEUS videos.

Compared with the SFT baselines, PGR-CEUS maintained a clear advantage, achieving win rates of approximately 76\% against Qwen2.5-3B (SFT) and 71\% against Qwen3-4B (SFT). Against Qwen3-4B (SFT), the loss rate was approximately 13\%, indicating that the judge favored PGR-CEUS in most pairwise comparisons. These results suggest that although supervised fine-tuning improves task-specific diagnostic performance, it does not necessarily ensure that generated reasoning is consistently grounded in the relevant key phases and associated imaging evidence. By explicitly incorporating phase localization, phase sequence, and resampling consistency into the training objective, PGR-CEUS aims to strengthen the correspondence between temporal imaging evidence and diagnostic conclusions.

\begin{table*}[h!]
\centering
\caption{Representative case study: reasoning traces and diagnostic conclusions from different models}
\footnotesize
\renewcommand{\arraystretch}{1.15}
\setlength{\tabcolsep}{4pt}
\begin{tabular}{
    >{\centering\arraybackslash}m{1.9cm}|
    >{\raggedright\arraybackslash}m{14cm}
}
\toprule
\textbf{Video} & \includegraphics[width=1.8cm]{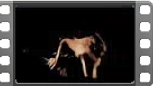} \\
\midrule
\textbf{Question} & Please analyze this contrast-enhanced ultrasound video and assess fallopian tube patency. First, think about the reasoning process, then provide your final answer. \\
\midrule
Qwen2.5-3B & \texttt{<think>}The provided image is a 3D ultrasound scan of a fetus in the uterus. The scan shows that the fetal head is in a normal position, with no obvious abnormalities such as breech presentation or malformations. Brain development appears normal, with visible gyri and sulci, indicating good brain development. Facial features, including the eyes, nose, and mouth, are clearly visible and appropriately positioned. Overall, the fetus appears to be in a stable position, with no signs of physical discomfort.\texttt{</think>}\texttt{<answer>}The scan shows no evidence of abnormal fetal presentation, such as breech presentation. No obvious abnormalities are observed in the brain structures, and the facial features are intact. These findings suggest that the fetus is likely in a normal position and developing healthily.\texttt{</answer>} \\
\midrule
Qwen3-4B & \texttt{<think>}The video shows a 3D ultrasound image of the pelvic region, in which the fallopian tubes appear as bright tubular structures against a relatively dark background. The fallopian tubes appear to be open because they are clearly visible, with no obvious wall thickening. The contrast agent enhances the visibility of the fallopian tubes, allowing their patency to be assessed. There are no signs of obstruction, such as narrowing or irregular morphology, suggesting that the fallopian tubes are open and functioning normally. Therefore, based on the visual evidence in the video, the fallopian tubes are patent.\texttt{</think>}\texttt{<answer>}Patent.\texttt{</answer>} \\
\midrule
Fleming-8B & \texttt{<think>}The contrast-enhanced ultrasound video shows contrast agent filling the fallopian tube, which is a favorable sign of tubal patency. The contrast agent flows smoothly through the tube, indicating the absence of obstruction or stenosis. The morphology and structure of the fallopian tube are clearly visualized, with a normal appearance and no obvious dilation or deformity. No filling defects are observed within the lumen, and there is no evidence of obstruction or residual fluid. Overall, the findings indicate good fallopian tube patency.\texttt{</think>}\texttt{<answer>}The fallopian tube is patent.\texttt{</answer>} \\
\midrule
Qwen2.5-3B(SFT) & \texttt{<think>}From this video we can analyze, at 00:00 the uterine cavity gradually fills after contrast injection, with no obvious filling defects. The contrast agent extends outward from both uterine cornua. At 00:10 the contrast agent enters the fallopian tubes from both uterine cornua. At 00:30 both fallopian tubes appear as cord-like structures extending distally from the uterine cornua. The tubes are slender, with smooth and naturally curved courses. The contrast agent advances smoothly through the lumens toward the distal ends, where contrast-filled bands and fimbrial spillage gradually become visible. At 00:20 rotation of the viewing angle reveals scattered, patchy contrast signals around both ovaries and within the pelvic cavity, indicating dispersion. This is a characteristic sign of free intraperitoneal spillage of contrast agent through the fimbrial ends of both fallopian tubes. The uterine cavity is adequately opacified, with contrast flowing through both fallopian tubes to their distal ends and spilling into the surrounding peritoneal cavity. These findings are consistent with the typical imaging pattern of bilateral fallopian tube patency.\texttt{</think>}\texttt{<answer>}Right fallopian tube  patent, left fallopian tube is patent.\texttt{</answer>} \\
\midrule
Qwen3-4B (SFT) & \texttt{<think>}From this video we can analyze, at 00:00 the uterine cavity gradually fills after contrast injection, assuming an inverted triangular shape, with no obvious filling defects. The contrast agent extends outward from both uterine cornua. At 00:10 the contrast agent enters the fallopian tubes from both uterine cornua. At 00:30 the contrast agent advances distally through both fallopian tubes, with contrast-filled bands and fimbrial spillage gradually becoming visible at the distal ends. At 00:30 rotation of the viewing angle reveals scattered, patchy contrast signals around the ovaries and within the pelvic cavity, indicating the characteristic sign of free passage of contrast agent into the peritoneal cavity. The uterine cavity fills well, and the contrast agent passes smoothly through the entire length of both fallopian tubes before dispersing freely around the fimbriae and within the pelvic cavity.\texttt{</think>}\texttt{<answer>}Right fallopian tube patent, left fallopian tube is patent.\texttt{</answer>} \\
\midrule
\textbf{PGR-CEUS (Ours)} & \texttt{<think>}From this video we can analyze, at  00:02,contrast agent begins to enter, and the uterine cavity is faintly visualized. At 00:05 the uterine cavity rapidly fills completely, forming an inverted triangular shape, with no obvious filling defects. At 00:10, the openings at both uterine cornua and the proximal portions of the fallopian tubes become relatively clearly visible. At 00:15, the lumen of the right fallopian tube becomes visible sequentially, appearing as a cord-like structure with a natural course. The tubal wall is smooth, and the contrast agent advances smoothly toward the distal end of the tube. At 00:23, contrast agent is observed spilling from the right fimbrial end. With probe rotation, contrast dispersion is visible around the right ovary and within the pelvic cavity, indicating right fallopian tube patency.In contrast, throughout the examination, only the uterine cornual region is visualized on the left side, with no clear visualization of the fallopian tube beyond a portion of its proximal segment. No continuous cord-like tubular structure is observed, and no contrast spillage is seen at the left fimbrial end. No contrast dispersion is observed around the left ovary or within the pelvic cavity.At 00:30 repeated probe rotation further confirms clear visualization of the entire right fallopian tube and contrast dispersion within the pelvic cavity. On the left side, contrast progression terminates in the proximal segment, while the middle, distal, and fimbrial portions remain unvisualized, with no contrast dispersion in the pelvic cavity.\texttt{</think>}\texttt{<answer>}\textbf{Right fallopian tube patent, left fallopian tube obstructed.}\texttt{</answer>} \\
\bottomrule
\end{tabular}
\label{tab:case-study}
\end{table*}

\noindent\textbf{Qualitative Results.}
Table~\ref{tab:case-study} presents a representative case of fallopian tube patency assessment, with the ground-truth diagnosis of right fallopian tube patency and left fallopian tube obstruction. The general-purpose VLMs fail to establish a reliable correspondence between the observed video content and the diagnostic conclusion. Qwen2.5-3B misinterprets the CEUS video as a fetal ultrasound examination, producing an irrelevant description, whereas Qwen3-4B recognizes the pelvic structures but infers patency primarily from their visual appearance without adequately considering the temporal evidence. Fleming-8B describes contrast flow as an indicator of patency but provides only a general conclusion and fails to distinguish the diagnostic status of the two sides. These outputs illustrate the limitations of the evaluated general-purpose and medical VLMs in interpreting CEUS-specific temporal evidence and producing side-specific diagnoses.

SFT improves the temporal structure of the generated reasoning. Both SFT models incorporate timestamps and describe the progression of contrast enhancement from the uterine cavity toward the fallopian tubes. However, both conclude that the two fallopian tubes are patent, contradicting the ground-truth diagnosis. In particular, their reasoning does not correctly distinguish the right-sided contrast spillage from the absence of clear visualization and fimbrial spillage on the left. This case suggests that improved temporal descriptions alone do not necessarily ensure correct interpretation of key-phase evidence or accurate side-specific diagnosis.

In contrast, PGR-CEUS provides a temporally localized analysis that distinguishes the enhancement patterns of the two sides. It identifies contrast progression through the right fallopian tube and subsequent fimbrial spillage, while noting that the left tube is not clearly visualized beyond its proximal segment and that no corresponding fimbrial spillage is observed. These observations support the correct conclusion of right fallopian tube patency and left fallopian tube obstruction. This representative case illustrates how explicitly linking key-phase observations to side-specific diagnostic conclusions can improve the interpretability of CEUS video reasoning.

\subsection{Ablation Study}

\begin{table}[h!]
\centering
\caption{Ablation study of PGR-CEUS modules}
\small
\begin{tabular}{l|ccc}
\toprule
Module & Accuracy & F1-Score & AUC \\
\midrule
w/o TAFS  & 0.712 & 0.703 & 0.753 \\
w/o StageI & 0.371 & 0.414 & 0.547 \\
w/o StageII & 0.658 & 0.675 & 0.721 \\
\midrule
PGR-CEUS & \textbf{0.783} & \textbf{0.791} & \textbf{0.836} \\
\bottomrule 
\end{tabular}
\label{tab:ablation-component}
\end{table}

To evaluate  the contributions of each module in PGR-CEUS, we conducted ablation studies by removing TAFS, Stage I, and Stage II from the full model. The results are reported in Table~\ref{tab:ablation-component}.

Removing TAFS reduces the accuracy from 0.783 to 0.712, the F1-score from 0.791 to 0.703, and the AUC from 0.836 to 0.753. The consistent degradation across all three metrics highlights the importance of adaptive frame sampling for CEUS video diagnosis. Under a limited frame budget, the selection of informative frames can affect whether diagnostically relevant enhancement phases are adequately represented. These results support the contribution of TAFS to preserving useful temporal evidence for subsequent diagnosis.

Removing Stage I leads to the largest performance degradation, with accuracy, F1-score, and AUC decreasing to 0.371, 0.414, and 0.547, respectively. This highlights the importance of initial CEUS-specific adaptation, without which the model struggles to generate outputs that meet task-specific diagnostic requirements. Removing Stage II also reduces performance, with accuracy, F1-score, and AUC dropping to 0.658, 0.675, and 0.721, respectively. This indicates that supervised fine-tuning alone is insufficient to achieve optimal performance, while the subsequent reward-guided optimization further improves diagnostic performance by encouraging phase localization, correct event ordering, and resampling consistency.

Overall, the ablation results show that removing any of the three components degrades performance across all evaluated metrics. TAFS contributes to the selection of informative temporal evidence, Stage I provides essential CEUS-specific adaptation, and Stage II yields further improvements through reward-guided optimization. These findings support the complementary roles of adaptive sampling and the two-stage training strategy in PGR-CEUS.

\begin{table}[h!]
\centering
\caption{Ablation study of the reward}
\small
\begin{tabular}{l|ccc}
\toprule
Reward & Accuracy & F1-Score & AUC \\
\midrule
w/o phase localization & 0.721 & 0.728 & 0.778 \\
w/o phase sequence & 0.734 & 0.746 & 0.791 \\
w/o resampling consistency & 0.729 & 0.731 & 0.763 \\
\midrule
Full reward & \textbf{0.783} & \textbf{0.791} & \textbf{0.836} \\
\bottomrule
\end{tabular}
\label{tab:ablation-reward}
\end{table}

\begin{figure*}[h!]
	\centering
    \includegraphics[width=1\linewidth]{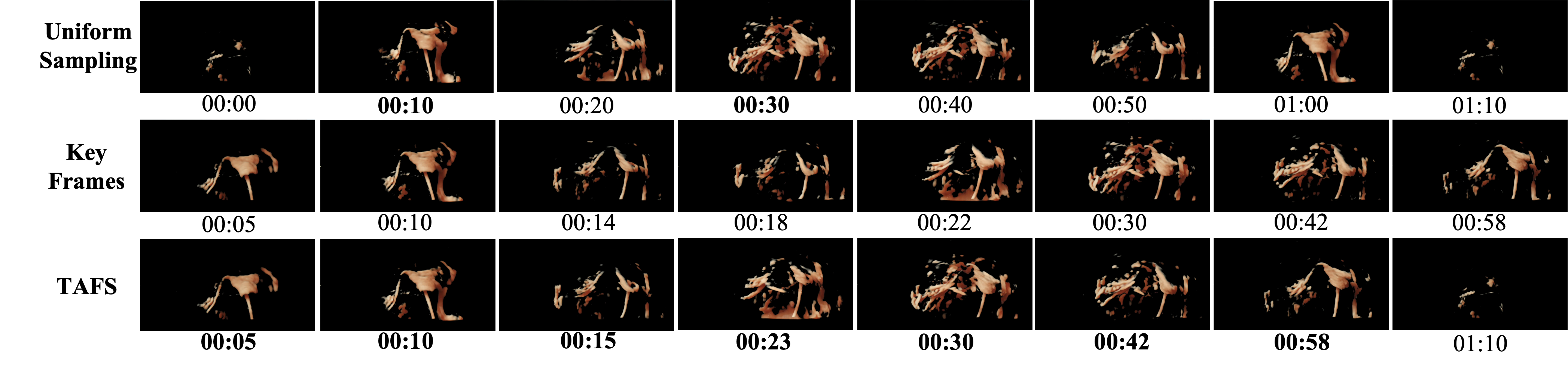}
	\caption{Comparison of TAFS and uniform sampling at 8 frames}
	\label{fig:figure4}
\end{figure*}

We further conducted ablation studies on the composite reward, with results reported in Table~\ref{tab:ablation-reward}. Removing the phase localization reward reduces accuracy, F1-score, and AUC to 0.721, 0.728, and 0.778, respectively, highlighting the value of explicit phase supervision. Removing the phase sequence reward yields scores of 0.734, 0.746, and 0.791, demonstrating the contribution of temporal ordering. Without the resampling consistency reward, the scores decrease to 0.729, 0.731, and 0.763, with the largest AUC reduction among the three variants. The full reward achieves the best performance across all metrics, confirming the complementary contributions of phase localization, temporal ordering, and resampling consistency.

Fig.~\ref{fig:figure4} compares uniform sampling and TAFS against expert-annotated key frames in a representative CEUS video. The eight annotated key frames occur at non-uniform intervals, with timestamps of 00:05, 00:10, 00:14, 00:18, 00:22, 00:30, 00:42, and 00:58, reflecting the temporal distribution of diagnostically relevant events. Uniform sampling selects frames at fixed intervals regardless of contrast-enhancement dynamics. Under the same budget of eight frames, it selects frames at 00:00 and 01:10, which do not coincide with the annotated key frames, and misses several intermediate key phases, including those at 00:14, 00:18, and 00:22. In contrast, TAFS selects frames at 00:05, 00:10, 00:15, 00:23, 00:30, 00:42, 00:58, and 01:10. Most of these selected frames closely correspond to the annotated key phases, particularly those at 00:05, 00:10, 00:30, 00:42, and 00:58. These observations illustrate that, under an identical frame budget, TIC-guided adaptive sampling can allocate frames more effectively around diagnostically relevant temporal phases than fixed-interval sampling.

\section{Conclusion}

We proposed PGR-CEUS, a phase-grounded and interpretable framework for CEUS video diagnosis. It integrates a time-intensity curve-guided adaptive frame sampling module with a two-stage training strategy based on supervised fine-tuning and group relative policy optimization. A composite reward incorporating phase localization, phase sequence, and resampling consistency further encourages diagnostic reasoning grounded in temporally localized imaging evidence. We also constructed CEUSBench, comprising 1,321 video-instruction pairs annotated with key phases, diagnostic conclusions, and explicit reasoning traces. Experimental results demonstrate that PGR-CEUS outperforms the evaluated general-purpose and medical VLM baselines in diagnostic performance and reasoning quality, achieving an accuracy of 0.783 and an improvement of 0.169 over Qwen3-4B (SFT), with the best results across all five diagnostic metrics. Ablation studies further validate the contributions of the proposed sampling strategy and reward components, while pairwise evaluations and qualitative analyses demonstrate improved temporal grounding and side-specific diagnostic reasoning. These findings highlight the potential of phase-aware sampling and reward-guided optimization for developing more accurate, interpretable, and verifiable CEUS video diagnostic systems. Future work will explore the generalizability of PGR-CEUS across broader CEUS applications and more diverse clinical datasets.

\appendices


\section*{REFERENCES}

\bibliographystyle{IEEEtran}
\bibliography{ref}

\end{document}